\documentclass[letterpaper]{article} 
\usepackage{aaai2027}  
\usepackage[hyphens]{url}  
\usepackage{graphicx} 
\usepackage{natbib}  
\usepackage{caption} 
\usepackage{algorithm}
\usepackage{algorithmic}
\usepackage{pifont}
\usepackage{booktabs}
\usepackage{multirow}
\usepackage{array}
\usepackage{amsmath}
\usepackage{amssymb}

\title{PR-Agent: A Collaborative Multi-Agent System with Proposal-to-Resolution Reasoning for Few-Shot Medical Image Segmentation}
\author{
    Zijie Shen\textsuperscript{\rm 1},
    Aiwen Liu\textsuperscript{\rm 2},
    Ahmad Muhammad\textsuperscript{\rm 1},
    Chengguang Zhu\textsuperscript{\rm 2}\corresponding
}
\affiliations{
    \textsuperscript{\rm 1}University of Electronic Science and Technology of China, Chengdu, 611731, Sichuan, China\\
    \textsuperscript{\rm 2}Micro-Intelligence, Shanghai, 201100, China\\
    \{shen.shenzijie795, nevereverinsomnia, Ahmadjameel7171, chengguang.zhusjtu\}@gmail.com
}

\begin{document}

\maketitle

\begin{abstract}
Few-shot medical image segmentation (FSMIS) aims to segment unseen targets from only a few annotated examples. Existing training-free methods primarily rely on visual correspondence to transfer support annotations, making them vulnerable to appearance variations and visually similar distractors. Although multimodal large language models (MLLMs) provide semantic reasoning capabilities, directly applying them to training-free FSMIS is often unstable and susceptible to hallucinations. To address these limitations, we propose PR-Agent, a training-free collaborative multi-agent framework based on proposal-to-resolution reasoning. Rather than making open-ended spatial predictions, PR-Agent constructs compact slice and point proposals from support-guided visual evidence and employs MLLMs to resolve them through constrained reasoning. Four specialized agents collaborate on key-slice selection, target localization, segmentation, and verification. A verification-driven feedback mechanism further evaluates segmentation quality and support--query semantic consistency, enabling unreliable predictions to be iteratively corrected before error propagation. Extensive experiments on eleven tasks across three medical image datasets demonstrate that PR-Agent achieves state-of-the-art overall performance among training-free FSMIS methods and substantially outperforms existing MLLM-based segmentation agents.
\end{abstract}

\section{Introduction}

Few-shot medical image segmentation (FSMIS) aims to segment anatomical structures or lesions using only a few annotated support examples~\cite{limReviewFewshotImage2025,dissanayakeFewshotLearningMedical2026a}. This paradigm is particularly valuable in medical imaging, where pixel-level annotations are costly and expertise-intensive~\cite{maSegmentAnythingMedical2024b,MedSAM2}. However, variations across patients, devices, and imaging protocols can cause substantial appearance differences in the same structure, while different structures may appear visually similar, making reliable support--query correspondence challenging~\cite{tengSingularPrototypePrototype2024a,tangFewshotMedicalImage2025,difd}. In this work, we consider a more challenging training-free \textbf{1-way 1-shot} setting: segmenting an entire query sequence from a single annotated support image, where the target typically appears only within a short contiguous range. Despite rapid advances, the field remains constrained by the mismatch between the need for fine-grained segmentation and the coarse spatial guidance provided by few support images.

To avoid task-specific retraining, existing training-free FSMIS methods typically integrate multiple pretrained vision models into a straightforward workflow~\cite{zhangPersonalizeSegmentAnything2023,he2025fewshotadaptationtrainingfreefoundation,zhuMAUPTrainingfreeMulticenter2026}. They first feed the support and query images into a shared visual backbone, such as DINOv2~\cite{oquab2024dinov2learningrobustvisual}, and then match visual features between the annotated support region and the query image to generate spatial prompts for SAM-series models~\cite{kirillovSegmentAnything2023a,raviSAM2Segment2024a}. However, substantial appearance variations and inter-structure similarities can cause purely visual matching to focus on background clutter or visually similar distractors, resulting in misplaced prompts and inaccurate segmentation~\cite{Yoon_2026_WACV}.

\begin{figure}[t]
    \centering
    \includegraphics[width=1\columnwidth]{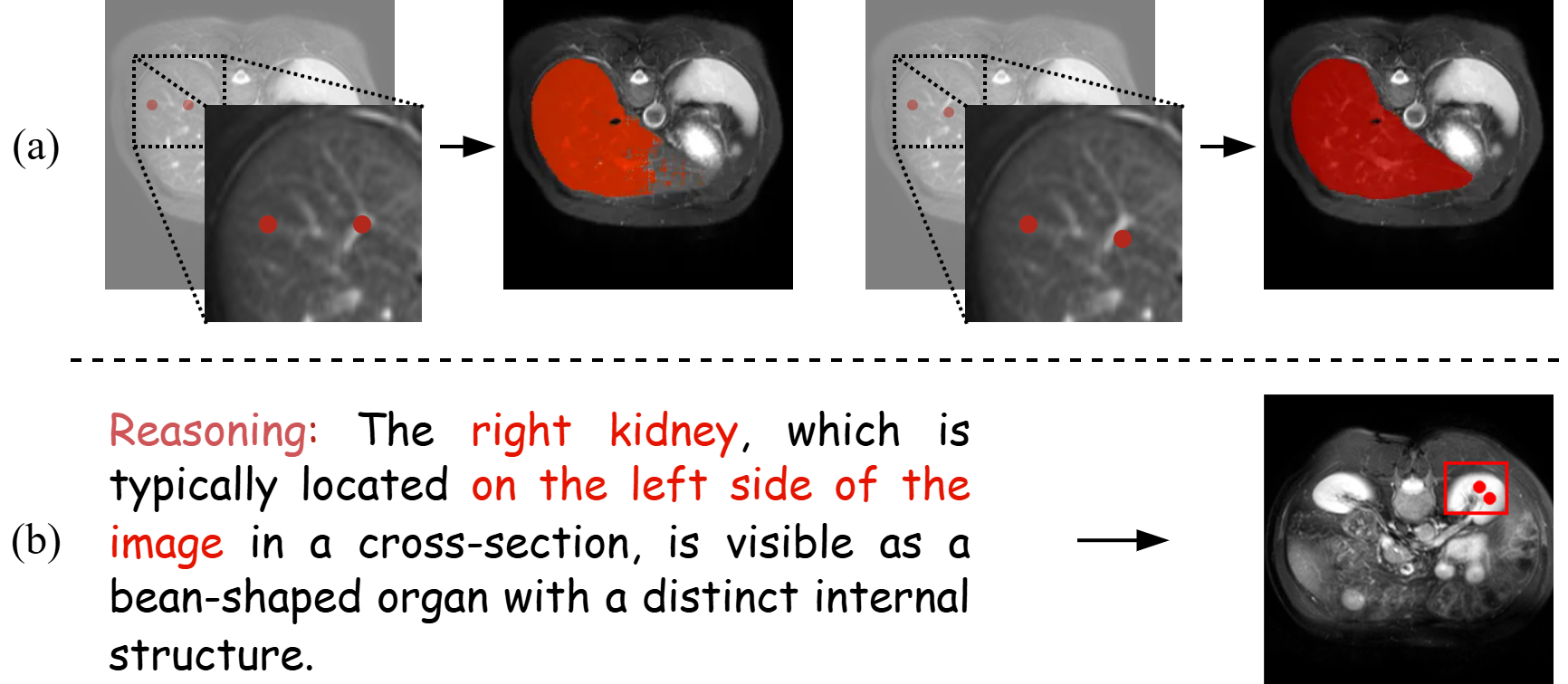}
    \caption{Limitations of using MLLMs in segmentation tasks. (a) Open-ended generation may produce unstable point coordinates, leading to substantially different segmentation results. (b) MLLMs may hallucinate spatial predictions that are inconsistent with their reasoning and visual evidence.}
    \label{motivation}
\end{figure}

Multimodal large language models (MLLMs) have demonstrated strong capabilities in semantic reasoning, visual understanding, and vision--language grounding, providing a promising way to complement purely appearance-based correspondence in training-free FSMIS~\cite{Lai_2024_CVPR,Ren_2024_CVPR,GLaMM,you2024ferret,li2024groundinggptlanguageenhancedmultimodalgrounding}. However, directly applying MLLMs to training-free FSMIS remains unreliable for two reasons: 1) the open-ended nature of MLLM generation can lead to unstable spatial predictions. For example, existing MLLM-based segmentation agents, such as MedSAM-Agent and IBISAgent, rely on MLLMs to generate coordinate-based point or box actions for invoking promptable segmentation models~\cite{liu2026medsamagentempoweringinteractivemedical,jiang2026ibisagentreinforcingpixellevelvisual}. When asked to localize the same target, the MLLM may generate different point locations across repeated inferences. Such variations can be particularly detrimental to segmentation, as illustrated in Figure~\ref{motivation}(a), where small differences in point locations result in substantially different segmentation masks; and 2) MLLMs are prone to hallucinations, producing spatial predictions that may not be faithfully grounded in the visual evidence~\cite{bai2025hallucinationmultimodallargelanguage,10.1145/3703155}. Although MedSAM-Agent and IBISAgent support multi-turn mask refinement, their interactions are primarily driven by the current prediction and segmentation-tool feedback, without a dedicated verification mechanism that explicitly checks whether the predicted region is semantically consistent with the support target. As shown in Figure~\ref{motivation}(b), an MLLM may correctly reason about the target identity and anatomical location but still place its prompt on a visually plausible yet incorrect structure. Without explicit support--query consistency verification, such hallucinated target localization may persist through subsequent refinement and eventually propagate across the query sequence.

These aforementioned limitations motivate the development of a reliable spatial reasoning framework that grounds semantic reasoning in visual evidence, constrains the spatial decision space, and verifies intermediate predictions before error propagation. Consequently, we propose \textbf{PR-Agent}, a collaborative \textbf{P}roposal-to-Resolution \textbf{R}easoning multi-\textbf{Agent} system consisting of four specialized agents for key-slice selection, target localization, segmentation, and verification. These agents collaborate through two core designs: 1) to mitigate the instability of open-ended MLLM generation, we introduce a proposal-to-resolution strategy for both slice selection and target localization. Instead of directly making unconstrained spatial predictions, the MLLM resolves among visual proposals constructed from image evidence, thereby constraining its decision space and improving prediction stability; and 2) to mitigate MLLM hallucinations, we introduce verification-driven feedback, where a Verification Agent evaluates segmentation quality and support--query semantic consistency, and routes unreliable predictions back for point-prompt refinement or key-slice reselection. This closed-loop collaboration enables erroneous decisions to be corrected before they propagate across the query sequence.

In summary, our contributions are fourfold:
\begin{itemize}
    \item We introduce \textbf{PR-Agent}, a training-free collaborative multi-agent system for FSMIS that coordinates four specialized agents without parameter updates.
    \item We develop \textbf{proposal-to-resolution reasoning} for slice selection and target localization, replacing unstable open-ended MLLM generation with constrained resolution over visual proposals for more stable spatial decision-making.
    \item We introduce \textbf{verification-driven feedback} to identify unreliable or hallucinated predictions and enable targeted correction before error propagation.
    \item Through comprehensive evaluations on eleven segmentation tasks across three datasets, PR-Agent achieves state-of-the-art overall performance in training-free FSMIS.
\end{itemize}

\section{Related Work}

\subsection{Few-Shot Image Segmentation}

Few-shot image segmentation (FSS) aims to segment unseen targets from a few annotated support examples and can be broadly categorized into \textbf{training-based} and \textbf{training-free} approaches. Training-based methods typically learn transferable support--query correspondence through episodic training, including prototype-based representation learning and query-aware feature interaction~\cite{wangPANetFewshotImage2019a,ouyangSelfsupervisedLearningFewshot2022,hansenAnomalyDetectioninspiredFewshot2022a,shenQNetQueryInformedFewShot2022,zhu2023few,chengFewshotMedicalImage2024,tengSingularPrototypePrototype2024a,huangPrototypeguidedGraphReasoning2025,tangFewshotMedicalImage2025,difd}. Although effective, they require task-specific training and may suffer from limited generalization under substantial domain shifts. In contrast, training-free methods leverage pretrained foundation models to transfer support annotations without parameter updates~\cite{he2025fewshotadaptationtrainingfreefoundation,11021654}. Existing approaches mainly derive spatial prompts from support--query feature correspondence~\cite{zhangPersonalizeSegmentAnything2023,ayzenbergProtoSAMOneShotMedical2024,liuMatcherSegmentAnything2024,xu2024sammpaapplyingsamfewshot}, with recent studies further improving support--query matching, prompt initialization, and prompt refinement~\cite{maoOnePolypIdentifies2025,zu2025rethinkingfewshotmedicalimage,zhuMAUPTrainingfreeMulticenter2026,liuSynPoBoostingTrainingfree2026}. Nevertheless, these methods remain largely dependent on visual similarity, making them vulnerable to appearance variations and visually similar distractors. Our work complements visual correspondence with semantic reasoning and verification-driven correction for more reliable training-free FSS.

\subsection{MLLM-based Agentic Segmentation}

Recent advances in MLLMs have enabled agentic segmentation systems that decompose segmentation into multi-step visual reasoning, target localization, tool invocation, and iterative refinement. Existing studies have explored such paradigms for image and video segmentation through keyframe reasoning, candidate-region selection, collaborative multi-agent reasoning, and reasoning--reflection loops~\cite{kao2026cotrvszeroshotchainofthoughtreasoning,jiang2026referagentcollaborativemultiagentreasoning,hao2026segagenttesttimemultimodalreasoning}. Similar ideas have been extended to biomedical imaging, where agent-based frameworks employ MLLMs to coordinate segmentation tools, verify targets, and iteratively refine predictions~\cite{jiang2026ibisagentreinforcingpixellevelvisual,liu2026medsamagentempoweringinteractivemedical,ge2026understandinghumanperspectivemultiagent}. Despite their effectiveness, these methods can still suffer from unstable spatial generation and unverified hallucinated decisions. Our PR-Agent addresses these issues through proposal-constrained reasoning and verification-driven feedback.

\section{Methodology}

\begin{figure*}[t]
    \centering
    \includegraphics[width=1.0\textwidth]{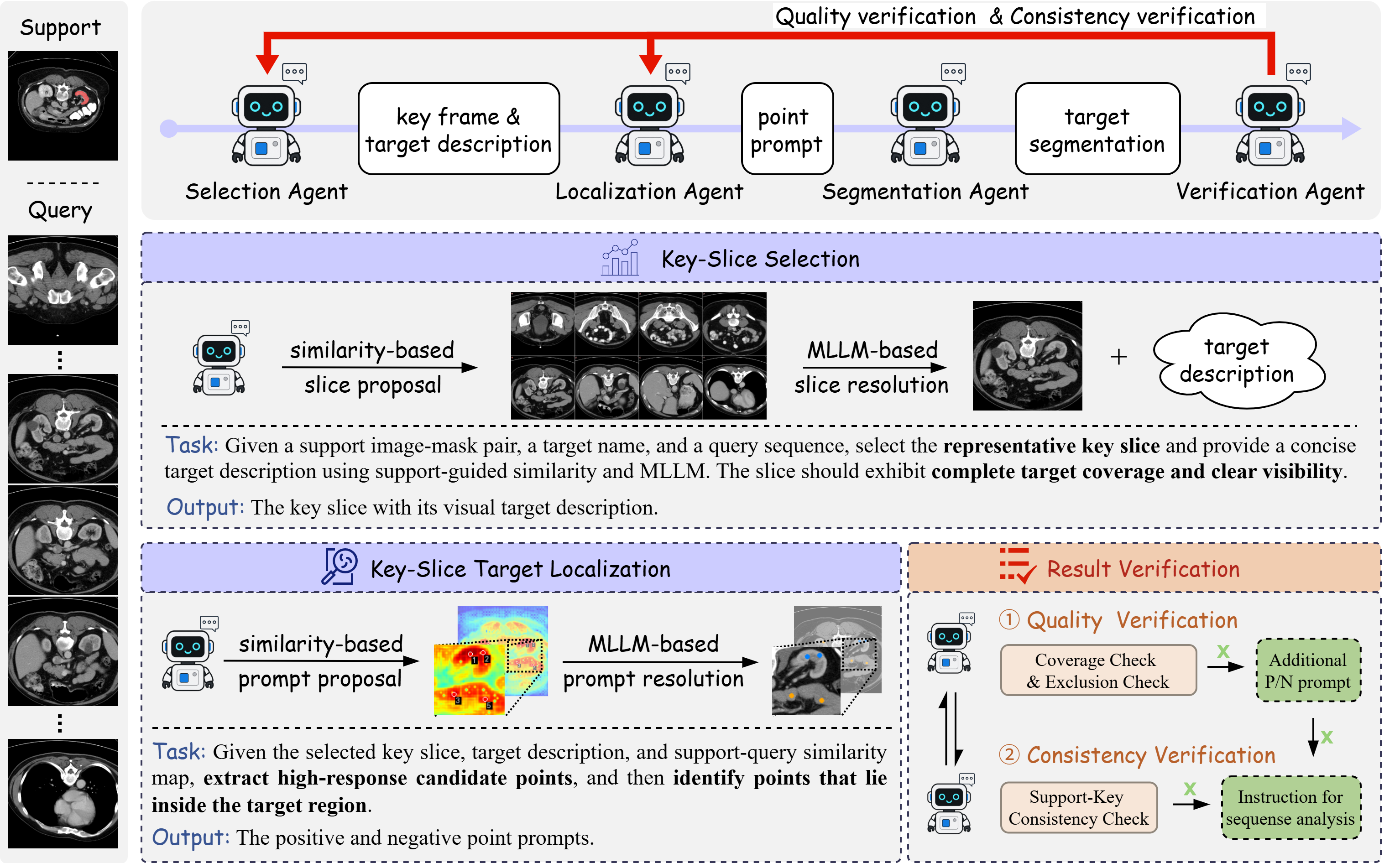}
    \caption{Overview of the proposed PR-Agent framework. Four specialized agents (Selection, Localization, Segmentation, and Verification) collaborate in a closed-loop workflow. The Selection and Localization Agents perform proposal-to-resolution reasoning to obtain a key slice and point prompts for SAM2, while the Verification Agent performs quality and consistency checks to route unreliable predictions back for prompt refinement or key-slice reselection.}
    \label{main}
\end{figure*}

\subsection{Task Definition}

Given an annotated support image--mask pair $(I_s,M_s)$ and a query sequence $\mathcal{I}_q=\{I_q^t\}_{t=1}^{T}$, training-free few-shot medical image segmentation aims to predict the corresponding mask sequence $\hat{\mathcal{M}}_q=\{\hat{M}_q^t\}_{t=1}^{T}$ without task-specific training or parameter updates.

Instead of treating inference as a single-pass transfer from the support annotation to the query sequence, we formulate it as an iterative refinement process. At iteration $k$, the intermediate state is defined as
\begin{equation}
    \mathbf{x}^{(k)} = \left( t^{(k)}, \mathcal{P}^{+,(k)}, \mathcal{P}^{-,(k)}, \hat{M}_q^{t^{(k)}} \right),
\end{equation}
where $t^{(k)}$ is the selected key slice, $\mathcal{P}^{+,(k)}$ and $\mathcal{P}^{-,(k)}$ are the positive and negative point prompts, and $\hat{M}_q^{t^{(k)}}$ is the corresponding segmentation. The state is updated through collaborative reasoning and verification feedback:
\begin{equation}
    \mathbf{x}^{(k+1)} = \mathcal{A}\left( \mathbf{x}^{(k)}; I_s, M_s, \mathcal{I}_q \right),
\end{equation}
until a reliable key-slice prediction is obtained and propagated to the entire query sequence.

\subsection{Overall Architecture}

As shown in Figure~\ref{main}, PR-Agent consists of four collaborative agents. The Selection Agent identifies a representative key slice, the Localization Agent generates target-aware point prompts, and the Segmentation Agent predicts the corresponding mask. The Verification Agent evaluates the current result and either accepts it, refines the point prompts, or triggers key-slice reselection. Through this feedback loop, PR-Agent progressively updates the intermediate inference state without parameter optimization.

\subsubsection{Selection Agent}

The Selection Agent $\mathcal{A}_{\mathrm{select}}$ identifies a representative target-containing query slice. To avoid directly comparing all query slices with an MLLM, it first constructs a compact proposal set according to support--query similarity and then resolves these proposals using semantic reasoning and inter-slice continuity.

\paragraph{Proposal Construction.}
Given the support feature map $\mathbf{F}_s$, the target prototype is obtained by masked average pooling:
\begin{equation}
    \mathbf{p}_s = \frac{\sum_{u} M_s(u)\mathbf{F}_s(u)}{\sum_{u} M_s(u)}.
\end{equation}
A dense cosine similarity map is computed between $\mathbf{p}_s$ and each query feature map. The query sequence is divided into $N$ consecutive intervals, and the slice with the highest similarity response in each interval is retained to form the proposal set $\mathcal{C}=\{c_n\}_{n=1}^{N}$.

\paragraph{Proposal Resolution.}
The proposed slices are presented to the MLLM in sequence order. For each proposal $c_n$, the agent predicts whether the target is present by jointly considering target appearance and inter-slice continuity. Among the target-containing proposals, the clearest and most complete slice is selected as the key slice $t^{(k)}$. The target range is estimated from the first and last positive proposals.

\paragraph{Feedback-driven Proposal Renewal.}
If the current key-slice prediction is rejected by the Verification Agent, the Selection Agent renews the proposals within the estimated target range while excluding the interval containing the rejected slice. A new key slice $t^{(k+1)}$ is then selected, thereby updating the slice-selection decision.

\subsubsection{Localization Agent}

\begin{figure}[t]
    \centering
    \includegraphics[width=1\columnwidth]{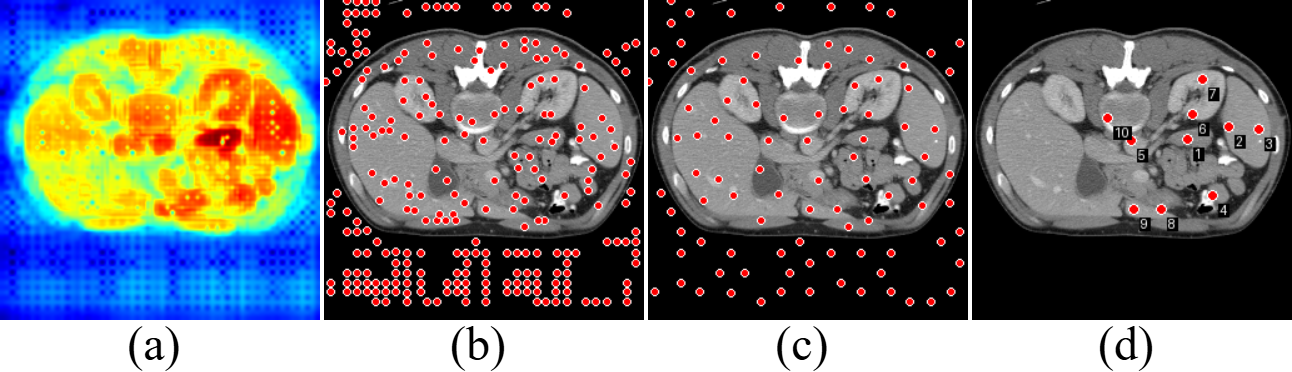}
    \caption{Visualization of point proposal construction in the Localization Agent. (a) Dense support--key similarity map of the selected key slice. (b) All local maxima extracted from the similarity map. (c) Local maxima retained after distance-based non-maximum suppression, which removes spatially redundant responses. (d) Final $\mathrm{TopK}$ point proposals ranked by their similarity scores.}
    \label{local_maximum}
\end{figure}

The Localization Agent $\mathcal{A}_{\mathrm{loc}}$ converts support--query similarity into reliable point prompts. Instead of directly asking the MLLM to predict coordinates, it first extracts candidate points from the similarity map and then lets the MLLM determine their semantic labels.

\paragraph{Proposal Construction.}
Given the key-slice similarity map $\mathbf{S}_q^{t^{(k)}}$, candidate points are obtained as shown in Figure~\ref{local_maximum}:
\begin{equation}
    \mathcal{P} = \operatorname{TopK}\left(\operatorname{NMS}\left(\operatorname{LocalMax}\left(\mathbf{S}_q^{t^{(k)}}\right)\right)\right).
\end{equation}
Local maximum detection captures high-response locations, while distance-based NMS removes spatially redundant candidates.

\paragraph{Proposal Resolution.}
The candidate points are marked on the key slice and presented to the MLLM. Each point $p_i$ is assigned a binary label $y_i$, producing
\begin{equation}
    \mathcal{P}^{+,(k)}=\{p_i\mid y_i=1\}, \qquad \mathcal{P}^{-,(k)}=\{p_i\mid y_i=0\}.
\end{equation}

\paragraph{Feedback-driven Prompt Refinement.}
If the predicted mask fails quality verification, the Verification Agent provides an additional candidate point. The Localization Agent determines its positive or negative label and updates the corresponding prompt set for re-segmentation.

\subsubsection{Segmentation Agent}

Given the current key slice and point prompts, the Segmentation Agent $\mathcal{A}_{\mathrm{seg}}$ employs SAM2 to predict
\begin{equation}
    \hat{M}_q^{t^{(k)}} = \operatorname{SAM2}\left( I_q^{t^{(k)}}, \mathcal{P}^{+,(k)}, \mathcal{P}^{-,(k)} \right).
\end{equation}
Once accepted by the Verification Agent, the key-slice mask is propagated bidirectionally through the query sequence using the memory mechanism of SAM2 to obtain $\hat{\mathcal{M}}_q$.

\subsubsection{Verification Agent}

The Verification Agent $\mathcal{A}_{\mathrm{verify}}$ controls the iterative refinement of PR-Agent. Given the current prediction, it performs two-stage verification: quality verification and support--key consistency verification.

\paragraph{Quality Verification.}
The agent first checks whether the predicted mask completely covers the target while excluding non-target regions. If false-positive regions are detected, the least similar point inside the predicted mask is selected:
\begin{equation}
    p_{\mathrm{new}} = \arg\min_{u\in\hat{M}_q^{t^{(k)}}} \mathbf{S}_q^{t^{(k)}}(u).
\end{equation}
If the target is incompletely segmented, the most similar point outside the predicted mask is selected:
\begin{equation}
    p_{\mathrm{new}} = \arg\max_{u\notin\hat{M}_q^{t^{(k)}}} \mathbf{S}_q^{t^{(k)}}(u).
\end{equation}
The new point is returned to the Localization Agent for prompt refinement, followed by re-segmentation. Within each trial, this mask refinement is performed for at most $N_1$ attempts. If the prediction still fails quality verification, the current trial is terminated and the Selection Agent is invoked to select a new key slice for the next trial.

\paragraph{Support--Key Consistency Verification.}
A prediction passing quality verification is further compared with the support target to determine whether both regions represent the same semantic object. If consistent, the current key-slice prediction is accepted and propagated through the query sequence. Otherwise, the current trial is terminated and a new trial is initiated through key-slice reselection.

The overall inference process allows at most $N_2$ trials, where each trial starts from a selected key slice and includes its localization, segmentation, and up to $N_1$ mask refinement attempts. If no prediction passes both verification stages within $N_2$ trials, the candidate whose masked query prototype has the highest cosine similarity to the support prototype is selected as the final key-slice prediction.

\section{Experiments}

\subsection{Experimental Setup}

\begin{table*}[!t]
    \centering
    \setlength{\tabcolsep}{5pt}
    \begin{tabular}{l|cccc|cccc|ccc|c}
        \hline
        \multirow{2}{*}{Method} & \multicolumn{4}{c|}{Abd-MRI} & \multicolumn{4}{c|}{Abd-CT} & \multicolumn{3}{c|}{Card-MRI} & \multirow{2}{*}{Mean} \\
        \cline{2-12}
        & RK & LK & Liver & Spleen & RK & LK & Liver & Spleen & LV-MYO & LV-BP & RV & \\
        \hline
        \multicolumn{13}{l}{\textit{Training-based Methods}} \\
        \hline
        ALPNet & 86.12 & 80.73 & 72.88 & 69.42 & 74.10 & 74.81 & 74.36 & 78.42 & \underline{68.21} & 83.46 & \underline{81.62} & 76.74 \\
        ADNet & 82.34 & 75.67 & 70.86 & 75.78 & 70.62 & 68.73 & 73.84 & 78.19 & 64.82 & 86.35 & 78.06 & 75.02 \\
        QNet & 83.08 & 76.11 & 75.06 & 76.31 & 69.78 & 68.04 & 6.58 & 60.31 & 66.38 & 88.72 & 78.84 & 68.11 \\
        RPTNet & 81.95 & 75.32 & 68.24 & 75.48 & 73.86 & 75.94 & 73.62 & 79.08 & 65.71 & 87.18 & 79.43 & 75.98 \\
        PGRNet & 87.18 & 82.74 & 72.41 & 73.59 & 74.36 & 75.21 & 77.43 & 78.04 & 67.91 & \underline{88.76} & 80.83 & 78.04 \\
        GMRD & 83.26 & \underline{85.08} & 73.84 & 75.05 & 66.12 & 69.83 & 76.84 & 75.16 & 67.56 & \textbf{89.41} & 81.18 & 76.67 \\
        DSPNet & \underline{87.61} & 83.16 & 72.63 & 74.07 & 74.99 & 73.87 & 78.61 & 79.64 & 65.34 & 87.21 & 80.26 & 77.94 \\
        DIFD & 85.86 & 80.58 & 74.61 & \underline{76.74} & 74.89 & 74.81 & 78.95 & 79.41 & \textbf{68.29} & 88.47 & 81.21 & \underline{78.53} \\
        \hline
        \multicolumn{13}{l}{\textit{Training-free Methods}} \\
        \hline
        PerSAM & 8.14 & 7.26 & 24.73 & 12.64 & 5.11 & 4.83 & 23.94 & 13.68 & 11.24 & 21.18 & 17.65 & 13.67 \\
        Matcher & 59.72 & 51.31 & 56.84 & 54.18 & 38.41 & 44.26 & 48.63 & 33.78 & 37.83 & 51.22 & 47.17 & 47.58 \\
        ProtoSAM & 73.48 & 68.72 & \underline{78.21} & 75.56 & 63.88 & 62.47 & 81.96 & 64.72 & 41.45 & 67.25 & 67.60 & 67.75 \\
        MAUP & 75.68 & 71.89 & 63.91 & 60.77 & 74.82 & 69.54 & 77.29 & 63.49 & 61.03 & 85.21 & 80.44 & 71.28 \\
        \hline
        \multicolumn{13}{l}{\textit{MLLM-based Methods}} \\
        \hline
        CoT-RVS & 47.86 & 76.20 & 67.54 & 70.91 & 53.21 & 67.63 & 64.05 & 48.33 & 24.21 & 40.78 & 30.96 & 53.79 \\
        MedSAM-Agent & 21.06 & 18.74 & 45.21 & 73.19 & \underline{82.13} & \underline{81.27} & \underline{84.59} & \underline{87.66} & 56.89 & 85.35 & 73.57 & 64.51 \\
        IBISAgent & 55.80 & 30.73 & 44.27 & 19.06 & 58.01 & 16.87 & 83.95 & 18.98 & 34.80 & 79.05 & 51.03 & 44.78 \\
        \textbf{PR-Agent} & \textbf{90.33} & \textbf{86.92} & \textbf{82.16} & \textbf{78.19} & \textbf{84.41} & \textbf{83.78} & \textbf{88.43} & \textbf{89.98} & 66.98 & 86.91 & \textbf{82.94} & \textbf{83.73} \\
        \hline
    \end{tabular}
    \caption{Performance comparison on the Abd-MRI, Abd-CT, and Card-MRI datasets in terms of Dice. Methods are grouped into training-based FSMIS methods, training-free FSMIS methods, and MLLM-based segmentation agents.}
    \label{tab:sota_abd_mri_ct_cmr}
\end{table*}

\subsubsection{Datasets}

We evaluate PR-Agent on eleven segmentation tasks across three publicly available medical image datasets, covering abdominal and cardiac structures in CT and MRI.
\begin{itemize}
    \item \textbf{Abd-MRI.} The abdominal MRI dataset is derived from the ISBI 2019 Combined Healthy Abdominal Organ Segmentation (CHAOS) Challenge~\cite{kavurCHAOSChallengeCombined2021b}. We evaluate four organs: the spleen, liver, left kidney (LK), and right kidney (RK).
    \item \textbf{Abd-CT.} The abdominal CT dataset is obtained from the MICCAI 2015 Multi-Atlas Abdomen Labeling Challenge~\cite{landman2015miccai}. We evaluate the same four abdominal organs as in Abd-MRI.
    \item \textbf{Card-MRI.} The cardiac MRI dataset is obtained from the MICCAI 2019 Multi-Sequence Cardiac MRI Segmentation Challenge~\cite{zhuangMultivariateMixtureModel2019a}. We evaluate three cardiac structures: left ventricular myocardium (LV-MYO), left ventricular blood pool (LV-BP), and right ventricle (RV).
\end{itemize}

\subsection{Implementation Details}

Following the 1-way 1-shot FSMIS protocol, we conduct five-fold cross-validation at the volume level~\cite{difd}. In each run, training-based methods are trained on four folds and evaluated on the held-out fold. The central slice of the first volume in the test fold is used as support, while the remaining volumes serve as queries for all methods. Results are averaged across runs. All slices are resized to \(256\times256\), converted to three channels, and evaluated using Dice.

PR-Agent uses Qwen3.7-Max~\cite{qwen3.7} via the Qwen API as the default MLLM backbone and SAM2 as the promptable segmentation model. All pretrained parameters remain frozen during inference, which is conducted on two NVIDIA RTX 3090 GPUs. We set $N=8$ for the Selection Agent and $K=5$ for $\mathrm{TopK}$ proposal selection in the Localization Agent. For the Verification Agent, the maximum numbers of quality-refinement attempts and key-slice trials are set to \(N_1=3\) and \(N_2=2\), respectively.

\subsection{Comparison Methods and Protocols}

We compare PR-Agent with representative training-based and training-free FSMIS methods, as well as MLLM-based segmentation agents. All MLLM-based agents are evaluated in a zero-shot manner. For CoT-RVS~\cite{kao2026cotrvszeroshotchainofthoughtreasoning}, we replace its base MLLM with Qwen3.7-Max. MedSAM-Agent~\cite{liu2026medsamagentempoweringinteractivemedical} and IBISAgent~\cite{jiang2026ibisagentreinforcingpixellevelvisual} use their officially released pretrained weights; as they do not support key-frame selection or sequence propagation, we provide the middle slice of the target-containing sequence for segmentation and propagate the predicted mask using SAM2. More implementation details, including the prompts and inference settings, are provided in the Appendix.

\subsection{Main Results}

Table~\ref{tab:sota_abd_mri_ct_cmr} reports the quantitative comparison across three datasets. PR-Agent achieves the best overall performance, with a mean Dice of \textbf{83.73\%}. Compared with the strongest training-based method, DIFD, PR-Agent improves the mean Dice by \textbf{5.20} percentage points (83.73\% vs. 78.53\%), despite requiring no task-specific training. Compared with the best training-free FSMIS method, MAUP, the improvement further increases to \textbf{12.45} points. PR-Agent also substantially outperforms existing MLLM-based segmentation agents. Compared with MedSAM-Agent, the strongest baseline in this group, PR-Agent improves the mean Dice by \textbf{19.22} points (83.73\% vs. 64.51\%). On Card-MRI, although PR-Agent falls slightly short of the best training-based results on LV-MYO and LV-BP, it achieves the highest performance on both tasks among all training-free FSMIS methods and MLLM-based segmentation agents. Moreover, while existing agents show considerable performance variations across different organs and datasets, PR-Agent maintains consistently strong performance. These results demonstrate the effectiveness of PR-Agent and its proposal-to-resolution reasoning with verification-driven refinement, achieving state-of-the-art overall performance for training-free FSMIS.

\subsection{Ablation Studies}

\begin{table}[t]
    \centering
    \begin{tabular*}{\columnwidth}{@{\extracolsep{\fill}}lcc@{}}
        \toprule
        Slice Selection & Point Selection & Dice (\%) \\
        \midrule
        Max-Sim (MS) & Proto-Sim (PS) & 26.8 \\
        $\mathcal{A}_{\mathrm{select}}$ & Proto-Sim (PS) & 31.5 \\
        Max-Sim (MS) & $\mathcal{A}_{\mathrm{loc}}$ & 73.2 \\
        $\mathcal{A}_{\mathrm{select}}$ & $\mathcal{A}_{\mathrm{loc}}$ & \textbf{80.5} \\
        \bottomrule
    \end{tabular*}
    \caption{MLLM proposal resolution vs. visual-similarity heuristics on Abd-MRI with fixed candidates and SAM2 propagation (verification disabled).}
    \label{tab:mllm_vs_sim}
\end{table}

\begin{table}[t]
    \centering
    \setlength{\tabcolsep}{3pt}
    \begin{tabular}{lcccc}
        \toprule
        Method & Dice (3 Runs, \%) & Range & Change (\%) & Var. \\
        \midrule
        OE & 36.79/44.81/41.78 & 8.02 & 92.50 & 0.0148 \\
        PR & 68.02/68.21/68.46 & \textbf{0.44} & \textbf{11.25} & \textbf{0.0003} \\
        \bottomrule
    \end{tabular}
    \caption{Repeated-run stability of Proposal-to-Resolution (PR) vs. Open-Ended coordinate generation (OE) across 3 runs on 80 matched 2D support--query pairs.}
    \label{tab:stability_pr_oe}
\end{table}

\begin{table}[t]
    \centering
    \begin{tabular*}{\columnwidth}{@{\extracolsep{\fill}}lccccc@{}}
        \toprule
        MLLM & RK & LK & Liver & Spleen & Mean \\
        \midrule
        Qwen3.6-Plus & \underline{90.21} & \textbf{87.56} & \underline{82.05} & 76.93 & \underline{84.19} \\
        Kimi-K2.5 & 90.09 & \underline{87.48} & 79.22 & \textbf{78.46} & 83.81 \\
        Qwen3.7-Max & \textbf{90.33} & 86.92 & \textbf{82.16} & \underline{78.19} & \textbf{84.40} \\
        \bottomrule
    \end{tabular*}
    \caption{Effect of different MLLM backbones on Abd-MRI.}
    \label{tab:mllm_ablation}
\end{table}

\begin{table}[!t]
    \centering
    \begin{tabular*}{\columnwidth}{@{\extracolsep{\fill}}ccccccc@{}}
        \toprule
        $\mathcal{V}_{\mathrm{qual}}$ & $\mathcal{V}_{\mathrm{con}}$ & RK & LK & Liver & Spleen & Mean \\
        \midrule
        \ding{51} & \ding{51} & \textbf{90.33} & \textbf{86.92} & \textbf{82.16} & \textbf{78.19} & \textbf{84.40} \\
        \ding{55} & \ding{51} & 89.47 & 86.11 & 77.93 & 77.18 & 82.67 \\
        \ding{55} & \ding{55} & 85.96 & 82.74 & 76.81 & 76.42 & 80.48 \\
        \bottomrule
    \end{tabular*}
    \caption{Effect of functions in the Verification Agent on Abd-MRI.}
    \label{tab:ablation_verification}
\end{table}

\subsubsection{MLLM Proposal Resolution vs. Visual Similarity}

To isolate the contribution of MLLM reasoning from SAM2 propagation, we fix the candidate slices/points and SAM2 propagation while disabling verification, comparing $\mathcal{A}_{\mathrm{select}}$ and $\mathcal{A}_{\mathrm{loc}}$ against visual-similarity heuristics (max-similarity slice MS and higher foreground/background prototype similarity PS). As shown in Table~\ref{tab:mllm_vs_sim}, pure visual similarity (MS+PS) achieves only 26.8\% Dice despite using identical SAM2 propagation. Replacing PS with $\mathcal{A}_{\mathrm{loc}}$ raises Dice to 73.2\%, and further adding $\mathcal{A}_{\mathrm{select}}$ reaches 80.5\% (since non-target structures can exhibit higher visual similarity than the true target). Additional ablations on slice-proposal construction ($S_{\mathrm{sim}}$ vs. $S_{\mathrm{center}}$: 84.40\% vs. 82.93\%) and support-slice position (83.50\%--84.40\% across relative positions $1/6$--$5/6$) are reported in the Appendix.

\subsubsection{Stability over Open-Ended Generation}

To directly evaluate prediction stability, we compare Proposal-to-Resolution (PR) against Open-Ended coordinate generation (OE) using the same backbone across three repeated runs on 80 matched random 2D support--query pairs. As shown in Table~\ref{tab:stability_pr_oe}, PR achieves much higher and more consistent Dice (68.02\%--68.46\%, range 0.44 points) than OE (36.79\%--44.81\%, range 8.02 points), while reducing selection change rate from 92.50\% to 11.25\% and coordinate variance from 0.0148 to 0.0003.

\subsubsection{Effect of MLLM Backbones}

To investigate the sensitivity of PR-Agent to the underlying MLLM, we replace the default Qwen3.7-Max with Qwen3.6-Plus and Kimi-K2.5 while keeping all other components unchanged. The results are reported in Table~\ref{tab:mllm_ablation}. PR-Agent maintains a mean Dice between 83.81\% and 84.40\% across the three MLLMs, demonstrating that its performance is not tied to a specific model. Qwen3.7-Max achieves the highest mean Dice of 84.40\%, outperforming Qwen3.6-Plus and Kimi-K2.5 by 0.21 and 0.59 percentage points, respectively. Meanwhile, Qwen3.6-Plus performs best on the LK, while Kimi-K2.5 achieves the highest Dice on the spleen, indicating minor model-specific variations across anatomical targets. Based on its superior overall performance, Qwen3.7-Max is adopted as the default MLLM in the remaining experiments.

\subsubsection{Effect of the Verification Agent}

We evaluate both verification stages in Table~\ref{tab:ablation_verification} and analyze verifier reliability on Abd-MRI (full summary table in Appendix). Removing quality verification $\mathcal{V}_{\mathrm{qual}}$ drops mean Dice from 84.40\% to 82.67\% (most noticeably on Liver, 82.16\% to 77.93\%), and further removing consistency verification $\mathcal{V}_{\mathrm{con}}$ drops it to 80.48\%. Using $\mathrm{Dice} > 0.9$ as a strict per-call correctness criterion, $\mathcal{V}_{\mathrm{qual}}$ was invoked 171 times (69 accepted, 102 rejected; excluding 3 rule-rejected cases): it rejects 66/79 low-quality masks (false-accept rate 13/79 = 16.46\%) while conservatively rejecting 36/92 high-quality masks (false-reject rate 36/92 = 39.13\%). Because $\mathcal{V}_{\mathrm{qual}}$ filters out most low-quality predictions upstream, 56/69 masks reaching $\mathcal{V}_{\mathrm{con}}$ are already high-quality, leaving only 13 low-quality cases; hence $\mathcal{V}_{\mathrm{con}}$ exhibits a high percentage false-accept rate (7/13 = 53.85\%) due to the small negative denominator, while rejecting 6/13 remaining errors with near-zero false rejections (1/56 = 1.79\%, 62 accepted / 7 rejected overall). Importantly, conservative false rejections in $\mathcal{V}_{\mathrm{qual}}$ rarely degrade final accuracy: among 56 rejected key slices, 44 executed point refinement (12 terminated early due to duplicate candidate points), improving Dice in 24/44 (54.55\%) cases (20 decreased). Even when all trials fail and fallback is triggered (18/80 = 22.50\% cases), fallback selects the highest prototype-similarity candidate already produced by earlier agents rather than an unguided prediction, yielding a net +3.92 Dice gain over disabling verification.

\begin{figure}[!t]
    \centering
    \includegraphics[width=1.0\columnwidth]{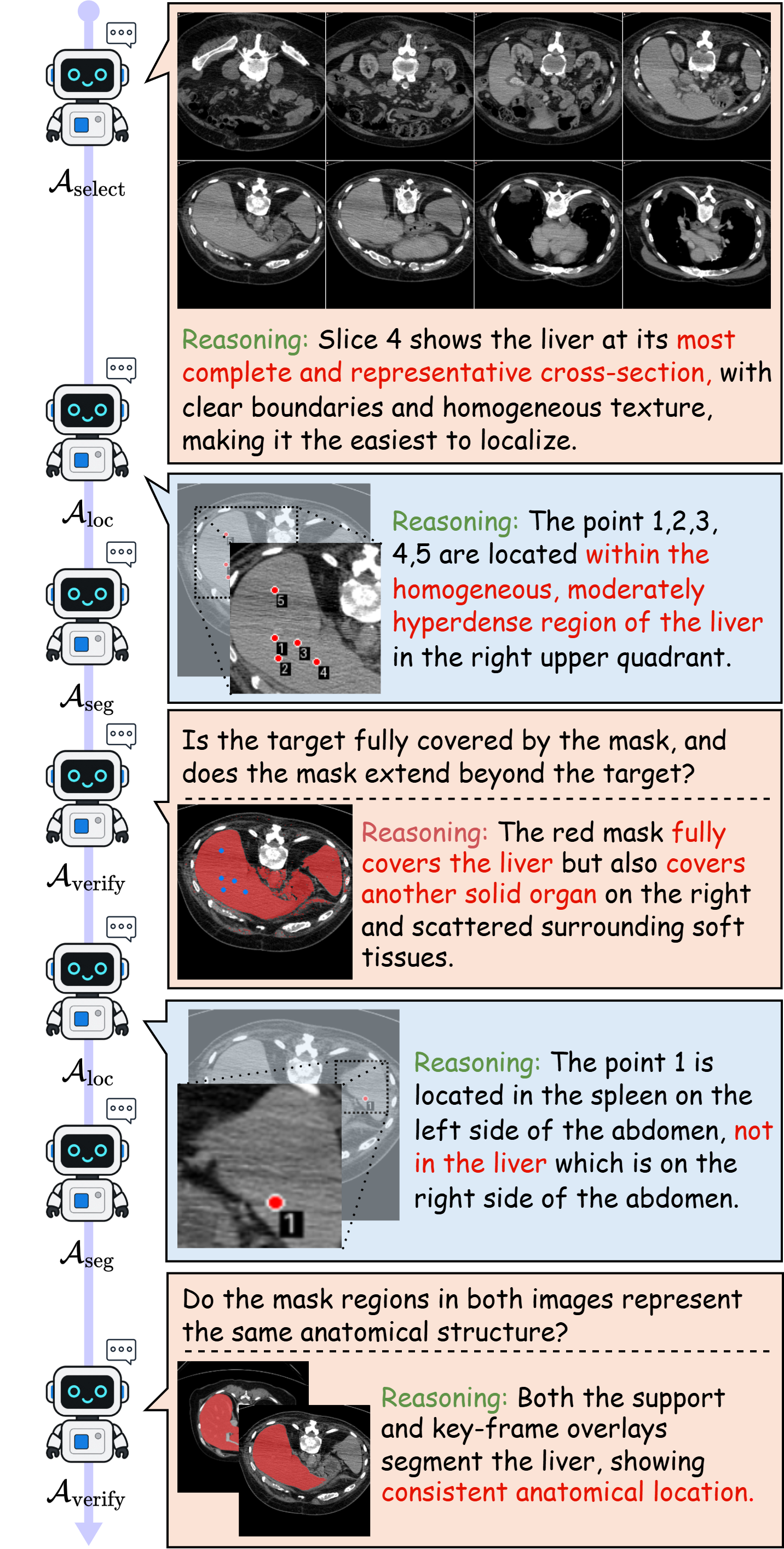}
    \caption{Qualitative visualization of the Verification Agent for correcting over-segmented liver predictions.}
    \label{pipeline_example}
\end{figure}

\begin{figure}[!t]
    \centering
    \includegraphics[width=1.0\columnwidth]{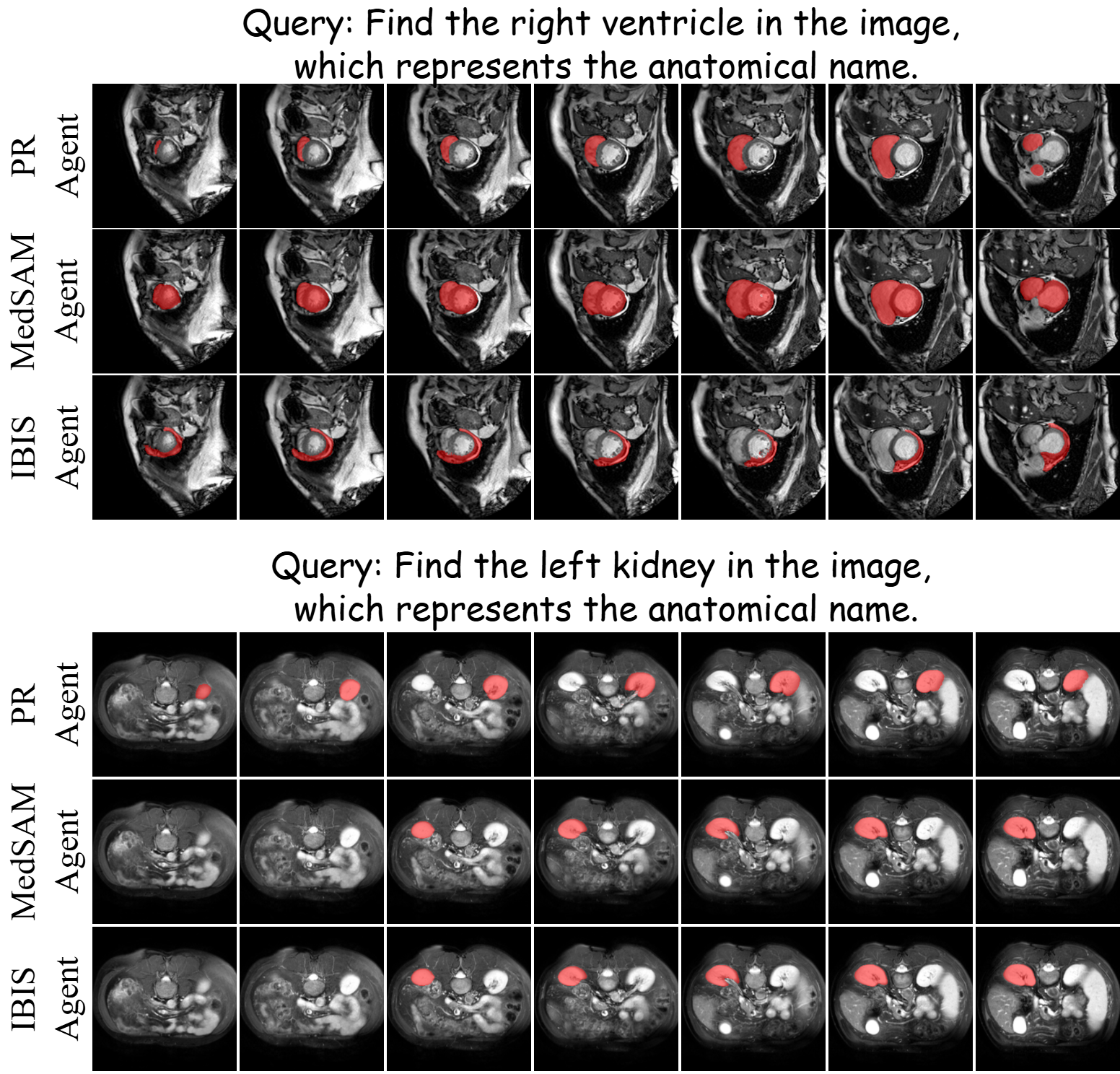}
    \caption{Qualitative comparison of our PR-Agent with MedSAM-Agent and IBISAgent.}
    \label{results}
\end{figure}

\subsubsection{Effect of Retry Budgets}

We study the effect of retry budgets on Abd-MRI (full breakdown in Appendix), where $N_1$ denotes maximum mask refinement attempts per key slice and $N_2$ denotes maximum key-slice trials. Removing verification ($N_1=0,N_2=1$) drops mean Dice to 80.48\% (63\,s per volume), whereas $(N_1,N_2)=(3,2)$ improves it to 84.40\% (102\,s). Further increasing budgets to $(3,3)$ or $(5,3)$ yields only marginal gains (84.63\% at 119\,s and 84.69\% at 128\,s), so we adopt $(3,2)$ as the default accuracy--efficiency trade-off.

\subsection{Qualitative Analysis}

\subsubsection{Verification-driven Refinement}

As shown in Figure~\ref{pipeline_example}, the Verification Agent effectively refines imperfect initial predictions. In the illustrated liver case, the initial point prompt produces an over-segmented mask containing irrelevant surrounding regions. The Verification Agent first identifies the unsatisfactory prediction through quality verification and provides feedback for refinement. It then performs consistency verification to assess whether the refined mask remains semantically aligned with the target indicated by the support image. Through this iterative verification process, PR-Agent progressively removes irrelevant regions and obtains a more accurate liver segmentation.

\subsubsection{Comparison with MLLM-based Agents}

Figure~\ref{results} compares PR-Agent with MedSAM-Agent and IBISAgent on two representative cases. In the right ventricle segmentation case, MedSAM-Agent incorrectly includes surrounding anatomical structures, while IBISAgent segments an incorrect organ. In contrast, PR-Agent accurately localizes the right ventricle and produces a cleaner mask. In the Abd-MRI left-kidney case, PR-Agent precisely segments the target organ, whereas both competing agents mistakenly segment the right kidney. These results further demonstrate that PR-Agent better preserves both segmentation quality and target consistency than existing MLLM-based agents.

\section{Conclusion}

We introduce PR-Agent, a training-free collaborative multi-agent system for few-shot medical image segmentation, which integrates proposal-to-resolution reasoning into key-slice selection and target localization to improve the reliability of spatial decision-making. We also propose a verification-driven feedback mechanism that performs quality and semantic-consistency verification to refine unreliable predictions and mitigate error propagation. Extensive experiments across eleven segmentation tasks on three public medical image datasets validate the effectiveness of PR-Agent. Furthermore, experiments with different MLLM backbones demonstrate that our framework is flexible and can be readily integrated with various pre-trained MLLMs.

\section*{Acknowledgments}
This work was supported in part by the Jiangsu Province High-Level Innovative Entrepreneurial Talent Introduction Plan, the Changzhou Longcheng Talent Program under Grant No. CQ20250117, and the National Natural Science Foundation of China under Grant No. 62371283.

\bibliography{aaai2027}

\appendix

\twocolumn[
\begin{@twocolumnfalse}
    \begin{center}
        {\LARGE\bfseries
        Appendix to ``PR-Agent: A Collaborative Multi-Agent System with Proposal-to-Resolution Reasoning for Few-Shot Medical Image Segmentation''\par}
    \end{center}

    \vspace{1em}
\end{@twocolumnfalse}
]

\section{More Qualitative Analysis}

\begin{figure}[!t]
    \centering
    \includegraphics[width=1.0\columnwidth]{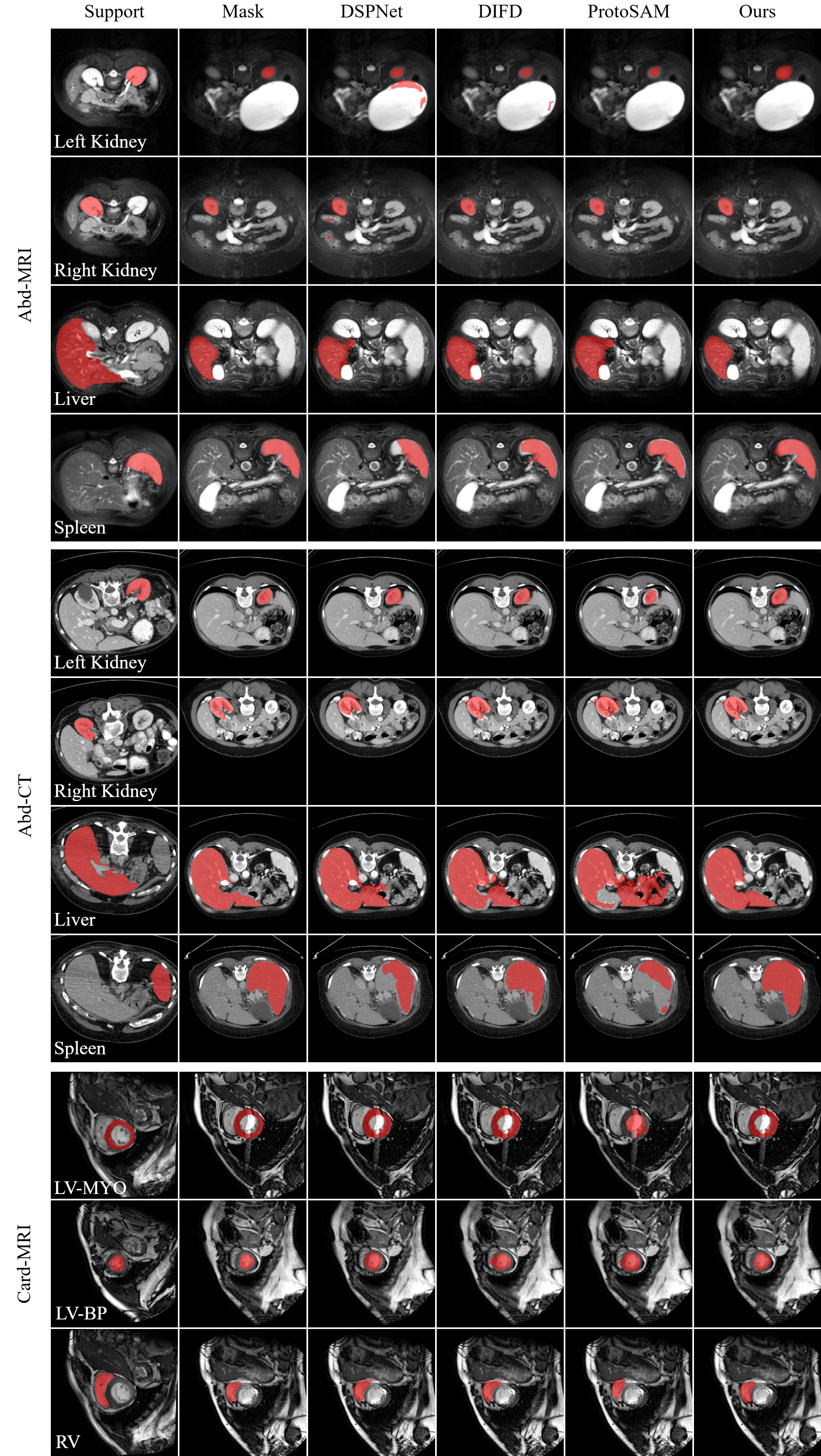}
    \caption{Qualitative comparison with representative FSMIS methods across eleven segmentation tasks. PR-Agent provides more complete masks and better suppresses visually similar non-target regions.
    }
    \label{sota}
\end{figure}

Figure~\ref{sota} presents a qualitative comparison of PR-Agent with three representative FSMIS methods, including DSPNet, DIFD, and ProtoSAM, across all eleven segmentation tasks. In the abdominal cases, competing methods often produce incomplete masks, inaccurate boundaries, or false-positive regions caused by visually similar surrounding structures. In contrast, PR-Agent generally yields more complete target regions with cleaner boundaries and is less likely to incorrectly segment anatomically similar distractors. For cardiac structures with relatively complex shapes and ambiguous boundaries, PR-Agent better preserves the structural continuity of the target while reducing leakage into adjacent tissues or chambers. These visual comparisons demonstrate that PR-Agent provides more reliable target localization, improved segmentation completeness, and stronger semantic consistency across different anatomical structures and imaging modalities.

\section{Additional Ablation Studies and Baseline Specifications}

\subsection{Verification Agent Statistics}

\begin{table}[!t]
    \centering
    \begin{tabular*}{\columnwidth}{@{\extracolsep{\fill}}lcc@{}}
        \toprule
        Verification Metric & Count & Rate (\%) \\
        \midrule
        $\mathcal{V}_{\mathrm{qual}}$ False Accept & 13 / 79 & 16.46 \\
        $\mathcal{V}_{\mathrm{qual}}$ False Reject & 36 / 92 & 39.13 \\
        $\mathcal{V}_{\mathrm{con}}$ False Accept & 7 / 13 & 53.85 \\
        $\mathcal{V}_{\mathrm{con}}$ False Reject & 1 / 56 & 1.79 \\
        \midrule
        Mask Repair Success & 24 / 44 & 54.55 \\
        Fallback Triggered & 18 / 80 & 22.50 \\
        \bottomrule
    \end{tabular*}
    \caption{Verification Agent error counts, refinement success, and fallback statistics on Abd-MRI ($\mathrm{Dice} > 0.9$ correctness criterion).}
    \label{tab:verifier_stats}
\end{table}

Table~\ref{tab:verifier_stats} summarizes the detailed Verification Agent decision statistics on Abd-MRI using $\mathrm{Dice} > 0.9$ as a strict per-call correctness criterion (excluding 3 rule-rejected cases in $\mathcal{V}_{\mathrm{qual}}$). For mask repair, 44 of 56 rejected key slices executed point refinement (12 stopped early due to duplicate candidate points), improving final Dice in 24/44 cases.

\subsection{Effect of Retry Budgets}

\begin{table}[!t]
    \centering
    \setlength{\tabcolsep}{3.5pt}
    \begin{tabular}{cccccccc}
        \toprule
        $N_1$ & $N_2$ & RK & LK & Liver & Spleen & Mean & Time (s) \\
        \midrule
        0 & 1 & 85.96 & 82.74 & 76.81 & 76.42 & 80.48 & 63 \\
        3 & 2 & 90.33 & 86.92 & 82.16 & 78.19 & 84.40 & 102 \\
        3 & 3 & 90.48 & 87.13 & 82.55 & 78.36 & 84.63 & 119 \\
        5 & 3 & \textbf{90.55} & \textbf{87.18} & \textbf{82.65} & \textbf{78.38} & \textbf{84.69} & 128 \\
        \bottomrule
    \end{tabular}
    \caption{Effect of different retry budgets and per-volume inference time on Abd-MRI.}
    \label{tab:ablation_retry_budget}
\end{table}

Table~\ref{tab:ablation_retry_budget} reports the per-organ Dice scores and average per-volume inference time under different retry budgets $(N_1, N_2)$ on Abd-MRI, where $N_1$ denotes the maximum number of mask refinement attempts per key slice and $N_2$ denotes the maximum number of key-slice trials. Setting $(N_1, N_2) = (3, 2)$ achieves a strong accuracy--efficiency balance (84.40\% mean Dice at 102\,s), whereas larger budgets such as $(3, 3)$ and $(5, 3)$ bring only marginal improvements at noticeably higher latency.

\subsection{Effect of Slice Proposal Construction}

\begin{table}[!t]
    \centering
    \begin{tabular*}{\columnwidth}{@{\extracolsep{\fill}}lccccc@{}}
        \toprule
        Strategy & RK & LK & Liver & Spleen & Mean \\
        \midrule
        $S_{\mathrm{center}}$ & 89.41 & 85.36 & 79.78 & 77.17 & 82.93 \\
        $S_{\mathrm{sim}}$ & \textbf{90.33} & \textbf{86.92} & \textbf{82.16} & \textbf{78.19} & \textbf{84.40} \\
        \bottomrule
    \end{tabular*}
    \caption{Effect of proposal construction function in the Selection Agent on Abd-MRI.}
    \label{tab:ablation_selection_proposal}
\end{table}

We further investigate the proposal construction strategy in the Selection Agent. As shown in Table~\ref{tab:ablation_selection_proposal}, $S_{\mathrm{center}}$ selects the center slice of each predefined gap as the proposal, whereas $S_{\mathrm{sim}}$ selects the slice with the highest support--query similarity within each gap. Replacing $S_{\mathrm{sim}}$ with $S_{\mathrm{center}}$ decreases the mean Dice from 84.40\% to 82.93\%, with the largest degradation of 2.38 percentage points on Liver. These results indicate that similarity-based selection yields more informative slice proposals than fixed-position sampling, facilitating subsequent target localization and segmentation.

\subsection{Effect of Support-Slice Position}

\begin{table}[!t]
    \centering
    \begin{tabular*}{\columnwidth}{@{\extracolsep{\fill}}lccccc@{}}
        \toprule
        Position & RK & LK & Liver & Spleen & Mean \\
        \midrule
        $1/6$ & 89.98 & 86.55 & 79.70 & 77.78 & 83.50 \\
        $2/6$ & 90.18 & 86.75 & 81.18 & 78.05 & 84.04 \\
        $3/6$ & \textbf{90.33} & \textbf{86.92} & \textbf{82.16} & \textbf{78.19} & \textbf{84.40} \\
        $4/6$ & 90.14 & 86.70 & 80.95 & 77.99 & 83.95 \\
        $5/6$ & 89.91 & 86.49 & 79.84 & 77.86 & 83.53 \\
        \bottomrule
    \end{tabular*}
    \caption{Effect of different support-slice positions on Abd-MRI. The support position is normalized within the target-containing slice range.}
    \label{tab:ablation_support_position}
\end{table}

We investigate the sensitivity of PR-Agent to the position of the annotated support slice. Specifically, we normalize the target-containing range of the support sequence and select the support slice at five relative positions, namely $1/6$, $2/6$, $3/6$, $4/6$, and $5/6$, while keeping all other settings unchanged. As shown in Table~\ref{tab:ablation_support_position}, selecting the central slice at $3/6$ achieves the best mean Dice of 84.40\%. Moving the support slice toward either boundary results in only a moderate performance decrease, with mean Dice scores of 83.50\% and 83.53\% at $1/6$ and $5/6$, respectively. In particular, RK, LK, and Spleen remain stable across different support positions, with variations of less than 0.5 percentage points. Liver is relatively more sensitive to support selection, decreasing from 82.16\% at the center to 79.70\% and 79.84\% near the two boundaries. This may be attributed to the larger variation in its cross-sectional appearance and visible extent across slices. Overall, these results demonstrate that PR-Agent is robust to support-slice selection.

\subsection{Sensitivity to Proposal Hyperparameters $(N, K)$}

On Abd-MRI, varying the number of slice proposals $N \in \{6, 8, 10\}$ (with $K=5$) yields mean Dice scores of 82.90\%, 84.40\%, and 83.81\%, respectively, while varying $K \in \{4, 5, 6\}$ (with $N=8$) yields 83.55\%, 84.40\%, and 84.68\%. This relative stability supports our default choice of $N=8$ and $K=5$.

\subsection{MLLM Baseline Configurations and Inference Cost}

\begin{table}[!t]
    \centering
    \small
    \setlength{\tabcolsep}{2.5pt}
    \begin{tabular}{llccc}
        \toprule
        Method & Backbone & Init & Calls & Time (s) \\
        \midrule
        MedSAM-Agent & Qwen3-VL (SFT) & OE & 2.3 & 152.9 \\
        IBISAgent & Qwen2.5-VL (SFT) & OE & 17.1 & 131.7 \\
        CoT-RVS & Qwen3.7-Max+seg-zero & OE & 2.0 & 43.8 \\
        PR-Agent & Qwen3.7-Max & P2R & 6.4 & 102.2 \\
        \bottomrule
    \end{tabular}
    \caption{Summary of MLLM-based baseline configurations and average per-volume inference overhead on Abd-MRI. All use query images, target text, and SAM2; PR-Agent additionally uses a support image--mask pair. OE: open-ended; P2R: proposal-to-resolution.}
    \label{tab:mllm_baselines_overhead}
\end{table}

Table~\ref{tab:mllm_baselines_overhead} summarizes the MLLM backbones, prompt-initialization paradigms, average MLLM calls, and per-volume inference times of all MLLM-based segmentation agents evaluated on Abd-MRI.

\begin{algorithm}[!t]
\caption{Verification-Driven Dual-Loop Refinement}
\label{alg:verification}
\begin{algorithmic}[1]
\REQUIRE Support pair $(I_s,M_s)$, query sequence $\mathcal{I}_q$, retry budgets $N_1$ and $N_2$
\ENSURE Predicted mask sequence $\hat{\mathcal{M}}_q$
\STATE $\mathcal{C}\gets\varnothing,\quad \mathcal{R}\gets\varnothing$
\FOR{$n=1$ to $N_2$}
    \STATE $t^{(n)}\gets
    \mathcal{A}_{\mathrm{select}}
    (I_s,M_s,\mathcal{I}_q;\mathcal{R})$
    \hfill $\triangleright$ Selection
    \STATE $(\mathcal{P}^{+,(0)},\mathcal{P}^{-,(0)})
    \gets
    \mathcal{A}_{\mathrm{loc}}
    (I_s,M_s,I_q^{t^{(n)}})$
    \FOR{$k=0$ to $N_1$}
        \STATE $\hat{M}_q^{t^{(n)}}\gets
        \mathcal{A}_{\mathrm{seg}}(I_q^{t^{(n)}},\mathcal{P}^{+,(k)},\mathcal{P}^{-,(k)})$
        \hfill $\triangleright$ Segment
        \STATE $\mathcal{C}\gets
        \mathcal{C}\cup
        \left\{
        \left(t^{(n)},\hat{M}_q^{t^{(n)}}\right)
        \right\}$
        \IF{$\mathcal{V}_{\mathrm{qual}}
        \left(\hat{M}_q^{t^{(n)}}\right)=1$}
            \IF{$\mathcal{V}_{\mathrm{con}}
            \left(
            (I_s,M_s),
            (I_q^{t^{(n)}},\hat{M}_q^{t^{(n)}})
            \right)=1$}
                \RETURN
                $\operatorname{Propagate}_{\mathrm{SAM2}}
                \left(
                \hat{M}_q^{t^{(n)}},
                \mathcal{I}_q
                \right)$
            \ELSE
                \STATE \textbf{break}
                \hfill $\triangleright$ Reselect key slice
            \ENDIF
        \ELSIF{$k<N_1$}
            \IF{false-positive regions are detected}
                \STATE $p_{\mathrm{new}}\gets
                \displaystyle
                \arg\min_
                {u\in\hat{M}_q^{t^{(n)}}}
                \mathbf{S}_q^{t^{(n)}}(u)$
            \ELSE
                \STATE $p_{\mathrm{new}}\gets
                \displaystyle
                \arg\max_
                {u\notin\hat{M}_q^{t^{(n)}}}
                \mathbf{S}_q^{t^{(n)}}(u)$
            \ENDIF
            \STATE $(\mathcal{P}^{+,(k+1)},\mathcal{P}^{-,(k+1)})\gets$\newline
            \hspace*{1em}$\mathcal{A}_{\mathrm{loc}}(p_{\mathrm{new}};\mathcal{P}^{+,(k)},\mathcal{P}^{-,(k)})$
            \hfill $\triangleright$ Update
        \ELSE
            \STATE \textbf{break}
            \hfill $\triangleright$ Reselect key slice
        \ENDIF
    \ENDFOR
    \STATE $\mathcal{R}\gets
    \mathcal{R}\cup\{t^{(n)}\}$
    \hfill $\triangleright$ Proposal renewal
\ENDFOR
\STATE $\mathbf{x}^{*}\gets
\displaystyle
\arg\max_{\mathbf{x}\in\mathcal{C}}
\cos\left(
\mathbf{p}_s,
\mathbf{p}_q(\mathbf{x})
\right)$
\hfill $\triangleright$ Fallback selection
\RETURN
$\operatorname{Propagate}_{\mathrm{SAM2}}
\left(
\hat{M}(\mathbf{x}^{*}),
\mathcal{I}_q
\right)$
\end{algorithmic}
\end{algorithm}

\section{More Details of Verification Procedure}

Algorithm~\ref{alg:verification} summarizes the verification-driven dual-loop refinement procedure. The outer loop performs at most $N_2$ key-slice trials. In each trial, the Selection Agent first determines a key slice $t^{(n)}$, after which the Localization and Segmentation Agents generate the point prompts and the corresponding mask $\hat{M}_q^{t^{(n)}}$. The inner loop then performs at most $N_1$ prompt-refinement attempts. If the mask fails quality verification $\mathcal{V}_{\mathrm{qual}}$, an additional point $p_{\mathrm{new}}$ is selected from the support--query similarity map and returned to the Localization Agent for prompt updating and re-segmentation. Once the mask passes quality verification, $\mathcal{V}_{\mathrm{con}}$ further evaluates its semantic consistency with the support target. A prediction passing both verification stages is accepted and propagated through the query sequence using SAM2. Otherwise, the current key slice is rejected and the Selection Agent initiates a new trial. If no prediction passes both verification stages within $N_2$ trials, PR-Agent selects the candidate with the highest cosine similarity between the masked query prototype and the support prototype for sequence propagation.

\section{Evaluation Protocol for MLLM-Based Agent Baselines}

All MLLM-based agent baselines are evaluated in a zero-shot manner,
without task-specific fine-tuning on the evaluated FSMIS datasets. To
ensure a consistent comparison, all methods receive exactly the same
textual prompt: \textit{``Find the $<$target name$>$ in the image,
which represents the anatomical name.''} Here, $<$target name$>$ is
replaced by the name of the anatomical structure to be segmented, such
as \textit{liver}, \textit{spleen}, \textit{left kidney}, or
\textit{right ventricle}.

\paragraph{CoT-RVS.}
CoT-RVS is originally designed for zero-shot referring video object
segmentation. We treat each medical image sequence as an ordered
slice sequence and directly apply its video segmentation pipeline.
For a fair comparison with PR-Agent, we replace its original MLLM
backbone with Qwen3.7-Max, which is also used as the default MLLM in
our method. The remaining inference settings follow its original
implementation.

\paragraph{MedSAM-Agent and IBISAgent.}
MedSAM-Agent and IBISAgent are designed for zero-shot evaluation on
single-image medical segmentation and do not provide key-slice
selection or sequence-level mask propagation. To adapt them to the
medical image sequence setting, we manually select the middle slice
of the target-containing range as their input. This setting provides
both methods with a representative slice in which the target is
present, thereby avoiding additional performance degradation caused
by the absence of a key-slice selection mechanism. Each agent first
produces a segmentation mask for the selected slice. The resulting
mask is then used as the initialization for SAM2 and propagated
bidirectionally across the query sequence to obtain the final
sequence-level prediction. Their officially released pretrained
weights remain frozen throughout evaluation.

\end{document}